\documentclass[letterpaper, 10 pt, conference]{ieeeconf}
\usepackage{cite}
\usepackage{booktabs}
\usepackage{multirow}
\usepackage{graphicx}
\ifdefined\pdfsuppressptexinfo
\fi
\usepackage{amsmath}
\usepackage{amssymb}
\usepackage{stfloats}
\usepackage{adjustbox}
\usepackage{xcolor}
\makeatletter
\let\NAT@parse\undefined
\makeatother
\usepackage[
    colorlinks=true,
    linkcolor=blue,
    citecolor=blue,
    urlcolor=blue,
    breaklinks=true,
    pdfborder={0 0 0}
]{hyperref}
\hypersetup{
    pdftitle={GOOD-LO: Geometry-Guided On-Demand Doppler Fusion for Robust FMCW LiDAR Odometry},
    pdfauthor={Xiaofeng Gao, Jibo Wang, Yuxuan Zhang, Yiliang Zhou, Zheng Fang}
}

\newcommand{\tblselffail}{\makebox[5.1em][c]{$\times$}}
\newcommand{\tblpublic}[2]{\makebox[2.15em][r]{#1}\makebox[0.5em][c]{/}\makebox[2.15em][l]{#2}}
\newcommand{\tblpublicfail}{\makebox[4.8em][c]{$\times$}}
\newcommand{\ct}{$^{\ast}$}
\newcommand{\tabnote}[1]{\par\vspace{1pt}%
  \begin{minipage}{\linewidth}\setlength{\parindent}{0pt}\scriptsize #1\end{minipage}}
\vspace{1pt}
\title{\LARGE\bfseries
GOOD-LO: Geometry-Guided On-Demand Doppler Fusion for Robust FMCW LiDAR Odometry
}

\IEEEoverridecommandlockouts
\author{Xiaofeng Gao, Jibo Wang, Yuxuan Zhang, Yiliang Zhou, and Zheng Fang\authorrefmark{1}%
\thanks{\authorrefmark{1}Corresponding author.}}

\begin{document}

\maketitle
\thispagestyle{empty}
\pagestyle{empty}

\begin{abstract}
Conventional LiDAR odometry can drift in geometrically degenerate environments and highly dynamic scenes.
Fortunately, frequency modulated continuous wave LiDAR provides per-point Doppler information that can help reduce this drift.
However, when many points in a scan come from a single moving object, they can bias ego-velocity estimates based on this Doppler information.
A fixed Doppler weight may also reduce pose estimation accuracy as geometric constraints change.
To address these challenges, we propose GOOD-LO, a robust LiDAR odometry method that fuses Doppler information on demand during scan registration.
First, we estimate ego-velocity based on the spatial coverage of inliers in a bird's-eye view.
Next, we compare the current geometric constraints with a baseline calibrated offline to set per-axis Doppler weights.
Finally, we use the estimated ego-velocity to constrain translation during pose optimization only along body axes where geometric constraints have weakened sufficiently.
Experiments on public and self-collected datasets demonstrate improved ego-velocity accuracy under dynamic interference and greater odometry robustness in geometrically degenerate environments.
\end{abstract}

\section{INTRODUCTION}
\label{sec:introduction}

Autonomous vehicles and mobile robots use odometry to track changes in position and orientation.
Conventional LiDAR odometry typically estimates this motion by aligning measured points with a local map~\cite{vizzo2023kissicp,dellenbach2022cticp,zheng2024trajlo}.
However, in geometrically degenerate environments, scan matching alone may be insufficient to estimate translation accurately in certain directions~\cite{zhang2016degeneracy,tuna2024xicp}.
In highly dynamic scenes, moving objects can cause incorrect correspondences~\cite{wang2026dynamicicp}.
In these situations, registration errors can accumulate and cause drift.

\looseness=-1
Fortunately, frequency modulated continuous wave (FMCW) LiDAR can help reduce this drift by measuring each point's radial velocity via the Doppler effect~\cite{wu2023picking,hexsel2022dicp}.
The LiDAR's ego-velocity can therefore be estimated by combining Doppler measurements along different lines of sight~\cite{wang2026dynamicicp}.
Several methods incorporate Doppler measurements into scan registration~\cite{hexsel2022dicp,wu2023picking,wu2026ctflo} to help estimate motion along directions with weak geometric constraints~\cite{noh2026trailodom}.

\begin{figure}[!t]
    \centering
    \includegraphics[width=0.9\columnwidth]{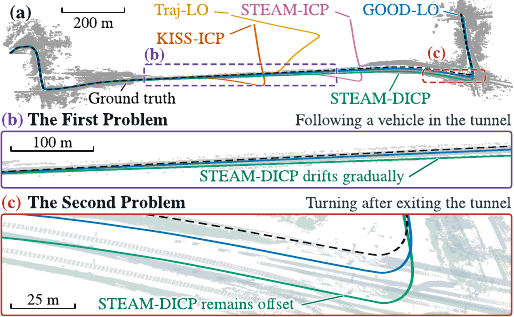}
    \caption{Odometry on a Boreas-RT highway--tunnel--highway route.
    (a) Estimated trajectories aligned at the initial pose and overlaid on the GOOD-LO map (gray).
    (b) As the test vehicle follows a large vehicle through the tunnel, the STEAM-DICP trajectory gradually diverges from the ground truth (dashed).
    (c) The offset persists at the turn beyond the tunnel.
    STEAM-DICP uses the same nominal Doppler weight in both segments~\cite{wu2023picking}.}
    \label{fig:teaser}
\end{figure}

However, as illustrated in Fig.~\ref{fig:teaser}, existing methods still face two problems.
First, many points in a scan may come from a single moving object.
These points can dominate the distribution of Doppler residuals~\cite{wang2026dynamicicp} and bias ego-velocity estimates obtained by random sample consensus (RANSAC)~\cite{doer_radar_velocity,zhao2024fmcwlio} or iteratively reweighted least squares (IRLS).
If this bias persists across scans, position errors can accumulate.
Second, a fixed Doppler weight~\cite{hexsel2022dicp,wu2026ctflo} may suppress drift in geometrically degenerate environments~\cite{wu2023picking} but reduce pose estimation accuracy when geometric constraints recover.
The weight should therefore adapt to changes in geometric constraints~\cite{noh2026trailodom}.
Even in well-constrained scenes, however, the limited field of view and nonuniform sampling of FMCW LiDAR can make geometric constraints vary across directions within a single scan.
If we assess degeneracy from these differences alone, we may mistake this sensor-induced anisotropy for geometric degeneracy.
Increasing the Doppler weight in such cases can make the pose estimate more sensitive to Doppler noise.

\begin{figure*}[!t]
    \centering
    \adjustbox{width=0.9\textwidth}{\includegraphics{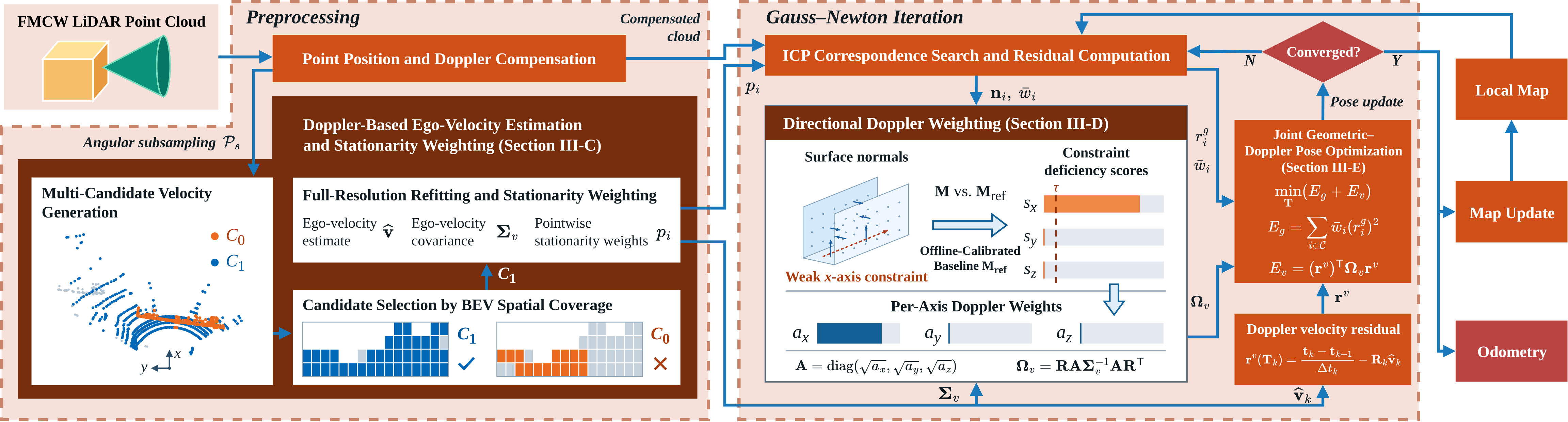}}
    \caption{Overview of GOOD-LO.
    Each scan yields an ego-velocity estimate, its covariance, and pointwise stationarity weights.
    Each iteration updates the per-axis Doppler weights and the pose.
    After convergence, only points with sufficiently small absolute Doppler residuals enter the local map.}
    \label{fig:system}
\end{figure*}

To address these problems, we propose GOOD-LO, a method for robust FMCW LiDAR odometry in highly dynamic scenes and geometrically degenerate environments.
To mitigate dynamic interference, we fit multiple ego-velocity candidates to compensated Doppler measurements.
Since static background points are typically more widely distributed than points on moving vehicles, we select the eligible candidate whose inliers occupy the most cells in a polar bird's-eye-view (BEV) grid.
We refit the selected candidate to obtain a robust ego-velocity estimate and compute pointwise stationarity weights from the resulting Doppler residuals.
To account for sensor-induced anisotropy, we calibrate a baseline matrix offline using FMCW LiDAR scans collected in well-constrained scenes.
During registration, we compare the current geometric constraint matrix with this baseline and use the relative reductions in constraint strength across directions to adjust the Doppler weight on each body axis.
Finally, we apply pointwise stationarity weights to the geometric residuals and per-axis weights to the Doppler velocity residual constructed from the ego-velocity estimate.
We optimize the pose using Gauss--Newton iterations.

This work makes three contributions.
\begin{itemize}
\item We propose a Doppler-based method for estimating ego-velocity.
It selects among ego-velocity candidates based on the BEV coverage of their inliers.
This method reduces ego-velocity estimation errors caused by moving objects.
The resulting pointwise stationarity weights limit the influence of moving points on scan registration.
\item We propose a geometry-guided method for on-demand Doppler fusion.
We use the Doppler velocity residual along a body axis only when geometric constraints weaken sufficiently relative to a baseline calibrated offline.
As the constraints weaken further, we increase the Doppler weight on that axis.
This method helps suppress drift in geometrically degenerate environments while preserving pose accuracy in well-constrained scenes.
\item We integrate these methods into GOOD-LO, a real-time FMCW LiDAR odometry system.
Extensive experiments on multiple datasets demonstrate \mbox{GOOD-LO}'s superior odometry robustness across diverse routes, including a 20\,km route with a 10\,km stretch of smooth-walled tunnel.
The GOOD-LO source code and our self-collected dataset will be released upon acceptance.
\end{itemize}

\section{RELATED WORK}
\label{sec:related_work}

\subsection{LiDAR Odometry and Geometric Degeneracy}
Successive LiDAR scans rarely sample the same surface points, so even correctly aligned scans can yield nonzero point-to-point residuals.
To address this, LOAM~\cite{zhang2014loam} matches points to local lines and planes, while SuMa~\cite{behley2018suma} uses surfels.
\mbox{KISS-ICP}~\cite{vizzo2023kissicp} instead uses point-to-point matching with an adaptive distance threshold and a robust loss.
To account for motion during a scan, \mbox{CT-ICP}~\cite{dellenbach2022cticp} interpolates between the start and end poses, whereas \mbox{Traj-LO}~\cite{zheng2024trajlo} jointly optimizes short trajectory segments in a sliding window.
Even after motion compensation, sparse or repetitive structures can leave some directions poorly constrained.
SuperLoc~\cite{superloc2024} assesses the risk of misalignment before optimization.
Other methods restrict pose updates in these directions~\cite{zhang2016degeneracy,tuna2024xicp} or regularize iterative closest point (ICP) registration~\cite{tuna2025informed}.

\subsection{Doppler-Based Ego-Velocity Estimation}
Radial velocity measurements from FMCW LiDAR and millimeter-wave radar can help estimate motion where geometric constraints are weak.
Wu~et~al.~\cite{wu2023picking} use these measurements to reduce drift in LiDAR odometry.
However, object motion also affects radial velocity and can bias ego-velocity estimates~\cite{wang2026dynamicicp,efear4d}.
Radar odometry methods mitigate this bias with robust losses~\cite{kramer_radar_velocity}, RANSAC~\cite{doer_radar_velocity}, or clustering by radial velocity~\cite{efear4d}.
For FMCW LiDAR, \mbox{Dynamic-ICP}~\cite{wang2026dynamicicp} estimates ego-velocity by robust regression and uses the resulting Doppler residuals to identify moving points.

\subsection{Doppler Fusion and Directional Weighting}
Beyond ego-velocity estimation, Doppler measurements can directly constrain scan registration.
DICP~\cite{hexsel2022dicp} jointly minimizes the geometric and pointwise Doppler residuals.
\mbox{STEAM-DICP}~\cite{wu2023picking} and CT-FLO~\cite{wu2026ctflo} evaluate these residuals along continuous-time trajectories.
Pang~et~al.~\cite{pang2024fmcw} instead use vehicle kinematics to model motion over short time intervals within each scan.
Need for Speed~\cite{yoon2023need}, Doppler-SLAM~\cite{wang2025dopplerslam}, and \mbox{FMCW-LIO}~\cite{zhao2024fmcwlio} fuse Doppler and inertial measurements for odometry, while \mbox{Free-Init}~\cite{zhao2024freeinit} uses them for initialization.

To account for geometric degeneracy, Papais et~al.~\cite{papais2026teachrepeat} use scan-to-map registration to correct the Doppler--inertial pose estimate only along well-constrained directions.
\mbox{TRaIL-Odom}~\cite{noh2026trailodom} gives more weight to radar returns along poorly constrained directions and increases the overall radar weight as directional differences in LiDAR constraints grow.
For FMCW LiDAR, however, a limited field of view and nonuniform sampling can cause such differences even in well-constrained scenes.

\section{METHODOLOGY}
\label{sec:method}

\subsection{System Overview}
\label{subsec:framework_overview}
Our goal is to estimate the pose $\mathbf T_k$ of the FMCW LiDAR at the end of scan $k$.
The rigid transformation $\mathbf T_k=(\mathbf R_k,\mathbf t_k)\in\mathrm{SE}(3)$ maps point coordinates from the LiDAR frame at that instant to the world frame.
Here, $\mathbf R_k\in\mathrm{SO}(3)$ is the rotation matrix and $\mathbf t_k\in\mathbb R^3$ is the translation vector.
We write the current pose as $\mathbf T=(\mathbf R,\mathbf t)$ and retain the scan index $k$ only when distinguishing between scans.

As shown in Fig.~\ref{fig:system}, GOOD-LO first transforms points into the scan-end frame and corrects their radial velocities for changes in the line of sight.
The \emph{Doppler-Based Ego-Velocity Estimation and Stationarity Weighting} module then uses the compensated scan to estimate ego-velocity and its covariance and to compute pointwise stationarity weights.

During scan-to-map registration, the \emph{Directional Doppler Weighting} module compares the current geometric constraints with a baseline calibrated offline and adjusts the Doppler weight on each body axis accordingly.
The \emph{Joint Geometric--Doppler Pose Optimization} module then combines the weighted geometric and Doppler constraints to update the pose $\mathbf T$.

\subsection{Measurement Models}
\label{subsec:measurement_models}
We use the LiDAR frame as the body frame and predict the LiDAR's motion during the current scan from its previous two poses~\cite{vizzo2023kissicp}.
Assuming constant body-frame linear and angular velocities during the scan, we transform each point from the LiDAR frame at its acquisition time $t_i$ to the scan-end frame.
Meanwhile, following FMCW-LIO~\cite{zhao2024fmcwlio}, we use the same motion prediction to correct each Doppler measurement for changes in the line of sight.
We denote the compensated scan by $\{(\mathbf x_i,z_i)\}_{i=1}^{N}$, where $\mathbf x_i\in\mathbb R^3$ and $z_i$ are the position and radial velocity of point $i$, respectively.

\textbf{Doppler model.}
The unit vector $\mathbf u_i=\mathbf x_i/\|\mathbf x_i\|_2$ points from the LiDAR origin to point $i$.
By convention, radial velocity is positive when the distance between the LiDAR and the point increases.
For a static point $i$, the measurement model for its radial velocity $z_i$ and the corresponding pointwise Doppler residual $e_i(\mathbf v)$ are given by~\cite{hexsel2022dicp,wu2023picking}
\begin{equation}
z_i=-\mathbf u_i^{\mathsf T}\mathbf v+\epsilon_i,
\qquad e_i(\mathbf v)=z_i+\mathbf u_i^{\mathsf T}\mathbf v,
\label{eq:doppler_measurement}
\end{equation}
where $\mathbf v\in\mathbb R^3$ is the scan-end velocity of the LiDAR origin in the body frame.
We use $\sigma_{\mathrm{dop}}$ as the nominal standard deviation of the Doppler error $\epsilon_i$.

\textbf{Geometric model.}
During scan-to-map registration, we transform $\mathbf x_i$ into the world frame using $\mathbf T$ and match it to a plane fitted to nearby points in the local map.
For each valid match $i\in\mathcal C$, we define the geometric residual as the signed point-to-plane distance,
\begin{equation}
r_i^g(\mathbf T)=\mathbf n_i^{\mathsf T}
(\mathbf R\mathbf x_i+\mathbf t)+d_i.
\label{eq:geometric_residual}
\end{equation}
Here, $\mathbf n_i$ and $d_i$ are the plane's unit normal and signed offset in the world frame, respectively.
We use the Geman--McClure kernel~\cite{vizzo2023kissicp} to assign lower geometric weights $w_i^g$ to matches with larger absolute residuals $|r_i^g|$, thereby reducing their influence on pose estimation.

\subsection[Doppler-Based Ego-Velocity Estimation and Stationarity Weighting]{%
  \raggedright Doppler-Based Ego-Velocity Estimation \mbox{and Stationarity Weighting}}
\label{subsec:bev_cascade}
\begin{figure}[!t]
\centering
\includegraphics[width=0.9\columnwidth]{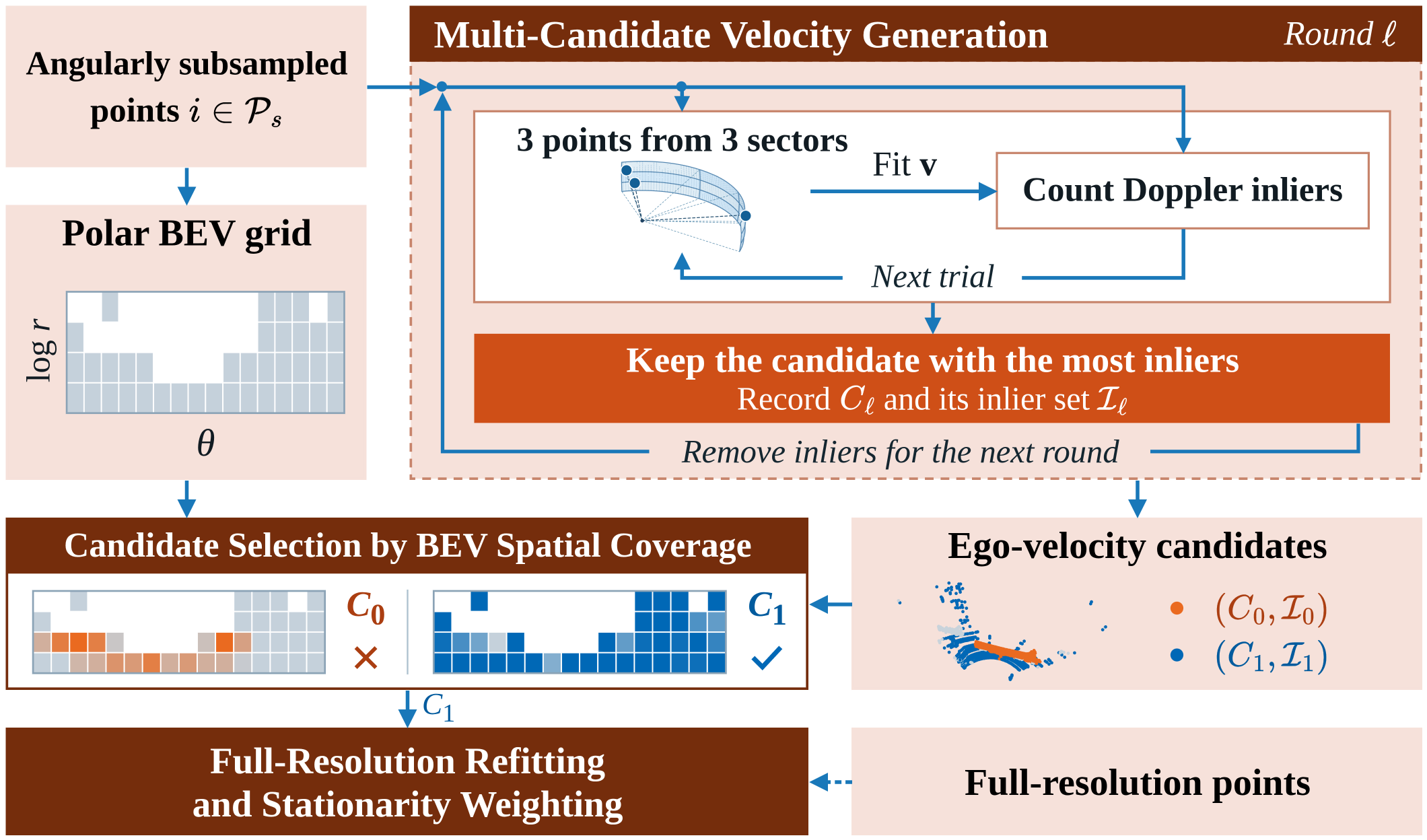}
\caption{Candidate selection by BEV spatial coverage.
Each RANSAC round retains the candidate with the most inliers.
The inliers of $C_0$ cluster on a moving vehicle, while those of $C_1$ span the static background and occupy more BEV cells.
We then refine $C_1$ using IRLS on the full-resolution inliers and derive pointwise stationarity weights from the residuals.}
\label{fig:bev_explanation}
\end{figure}

When estimating $\mathbf v$ from the Doppler model in~\eqref{eq:doppler_measurement}, we do not know in advance which points are static.
As shown in Fig.~\ref{fig:bev_explanation}, Doppler measurements from static background points and those from points on a moving vehicle can yield different ego-velocity estimates.
Therefore, we retain multiple candidates and compare the BEV spatial coverage of their inliers to select one for refitting.

\subsubsection{Multi-Candidate Velocity Generation}
We fit the Doppler model in~\eqref{eq:doppler_measurement} using multiple rounds of RANSAC, retaining one ego-velocity candidate per round.
Before the first round, we filter the compensated scan by range and denote the retained point indices by $\mathcal P\subseteq\{1,\ldots,N\}$.
To reduce the cost of evaluating Doppler residuals, we subsample these points using an azimuth--elevation grid.
We retain one representative point per occupied cell and denote the resulting index set by $\mathcal P_s\subseteq\mathcal P$.

Even after subsampling, points in neighboring cells can have nearly parallel lines of sight.
Their Doppler measurements then constrain motion primarily along a single direction.
To sample a wider range of viewing directions, we group the points indexed by $\mathcal P_s$ into $3\times3$ azimuth--elevation sectors.
In each RANSAC trial, we draw one point from each of three distinct sectors and use the three Doppler measurements to solve~\eqref{eq:doppler_measurement} for a 3D ego-velocity candidate $\mathbf v$.
We then classify each remaining point $i$ as an inlier if $|e_i(\mathbf v)|<3\sigma_{\mathrm{dop}}$.
At the end of round $\ell$, we retain the candidate $C_\ell$ with the most inliers and record its inlier set $\mathcal I_\ell$.
We then remove these inliers so they cannot dominate subsequent RANSAC rounds.

\subsubsection{Candidate Selection by BEV Spatial Coverage}
To compare how widely each candidate's inliers are distributed, we map all subsampled points ($i\in\mathcal P_s$) to a common polar BEV grid.
Since distant points tend to be sparser, we widen radial bins with range.
The grid is uniform in azimuth $\theta=\operatorname{atan2}(x_{i,y},x_{i,x})$ and in log range $\log r$, where $r=\|\mathbf x_i\|_2$ is the slant range.

Let $\mathcal B(\cdot)$ map a set of point indices to the set of distinct BEV cells occupied by those points.
For each candidate $C_\ell$, the inlier ratio $F_\ell$ and BEV spatial coverage $B_\ell$ are
\begin{equation}
F_\ell=\frac{|\mathcal I_\ell|}{|\mathcal P_s|},
\qquad B_\ell=\frac{|\mathcal B(\mathcal I_\ell)|}{|\mathcal B(\mathcal P_s)|}.
\label{eq:bev_scores}
\end{equation}
We retain only candidates that meet both the $F_\ell$ and $B_\ell$ thresholds.
Selection fails if none qualify or if the two highest $B_\ell$ values differ by less than a preset margin.
Otherwise, we select the candidate with the highest $B_\ell$ for refitting.

\subsubsection{Full-Resolution Refitting and Stationarity Weighting}
The selected candidate may have additional inliers among the points omitted during subsampling.
Therefore, we use this candidate to compute the Doppler residual for every point $i\in\mathcal P$ in the full-resolution point cloud.
The indices of points with absolute residuals below $3\sigma_{\mathrm{dop}}$ form the inlier set $\mathcal I$.
We then refine the ego-velocity estimate by applying IRLS to the Doppler measurements of all these inliers.

Points on moving objects can still pass the inlier test.
We therefore update the Cauchy weights $w_i$ during IRLS so that measurements with larger absolute Doppler residuals contribute less to the fit.
These weights depend on the residual scale $\sigma_d$, which we estimate from the median absolute deviation of the inlier residuals.
When the inlier viewing directions span $\mathbb R^3$, we compute the refined ego-velocity estimate $\widehat{\mathbf v}$ and its covariance $\boldsymbol\Sigma_v$ as
\begin{equation}
\begin{aligned}
\widehat{\mathbf v}
&=\arg\min_{\mathbf v}\sum_{i\in\mathcal I}w_i e_i(\mathbf v)^2,\\
\boldsymbol\Sigma_v
&=\gamma_v^2\sigma_d^2(\mathbf U^{\mathsf T}\mathbf W\mathbf U)^{-1},
\end{aligned}
\label{eq:velocity_covariance}
\end{equation}
where $\mathbf U$ has one row $\mathbf u_i^{\mathsf T}$ per inlier $i\in\mathcal I$, and $\mathbf W=\operatorname{diag}(w_i)$ contains the final IRLS weights in the same order.
To account for unmodeled errors, we multiply the standard deviation of each velocity component by $\gamma_v$.

The Cauchy weights $w_i$ in~\eqref{eq:velocity_covariance} apply only to the inliers $i\in\mathcal I$ used for ego-velocity estimation.
However, points outside $\mathcal I$ can also contribute to scan registration.
To limit the influence of moving objects on the geometric residuals in~\eqref{eq:geometric_residual}, we compute a stationarity weight $p_i\in(0,1]$ for each point $i\in\mathcal P$ whenever $\widehat{\mathbf v}$ is valid,
\begin{equation}
p_i=\frac{c^2}{c^2+e_i(\widehat{\mathbf v})^2}.
\label{eq:static_confidence}
\end{equation}
Here, $c=\max(3\sigma_d,0.3\,\mathrm{m/s})$.
A larger $p_i$ indicates closer agreement between $z_i$ and the prediction for a static point in~\eqref{eq:doppler_measurement}.
After registration converges, we insert only points satisfying $|e_i(\widehat{\mathbf v})|\le c$ into the local map.
If candidate selection or refitting fails, we use geometry-only registration and skip the map update.

\subsection{Directional Doppler Weighting}
\label{subsec:directional_shaping}
When the ego-velocity estimate $\widehat{\mathbf v}$ from~\eqref{eq:velocity_covariance} is valid, we hold it fixed throughout scan registration.
Its influence on pose estimation, however, should vary as the point-to-plane matches and geometric constraints change.
At each iteration, we compare the current geometric constraints with a baseline calibrated offline to account for sensor-induced anisotropy.
This determines whether and how strongly the Doppler velocity residual constrains translation along each body axis.

\subsubsection{Current and Baseline Geometric Constraints}
From~\eqref{eq:geometric_residual}, the gradient of the point-to-plane residual with respect to translation is $\nabla_{\mathbf t}r_i^g=\mathbf n_i$.
Thus, a world-frame translation $\delta\mathbf t$ along the plane normal changes $r_i^g$, whereas one parallel to the plane leaves it unchanged.
We hold the matches and their weights $\bar w_i$ fixed and compare how the point-to-plane residuals change for translations of equal length in different directions.
A larger weighted sum of squared changes in the residuals indicates a stronger geometric constraint in that direction.
Since the Doppler measurements in~\eqref{eq:doppler_measurement} directly constrain only translational velocity, we extract the $3\times3$ translation block $\mathbf H_g^{tt}$ of the $6\times6$ Gauss--Newton Hessian $\mathbf H_g$ for the geometric term.

We express $\mathbf H_g^{tt}$ in the body frame to compare constraints along the body axes.
The plane normals have unit length, so $\mathrm{tr}(\mathbf H_g^{tt})=\sum_{i\in\mathcal C}\bar w_i$.
To remove the effect of uniform weight scaling while preserving relative constraint strengths, we normalize the trace to $3$ with $\mathcal N(\mathbf X)=3\mathbf X/\mathrm{tr}(\mathbf X)$, yielding the geometric constraint matrix $\mathbf M$ for the scan.
\begin{equation}
\begin{gathered}
\sum_{i\in\mathcal C}\bar w_i(\mathbf n_i^{\mathsf T}\delta\mathbf t)^2
=\delta\mathbf t^{\mathsf T}\mathbf H_g^{tt}\delta\mathbf t,\\
\mathbf H_g^{tt}=\sum_{i\in\mathcal C}\bar w_i\mathbf n_i\mathbf n_i^{\mathsf T},\quad
\mathbf M=\mathcal N(\mathbf R^{\mathsf T}\mathbf H_g^{tt}\mathbf R).
\end{gathered}
\label{eq:current_profile}
\end{equation}

For offline calibration, we use separate sequences in which geometry strongly constrains translation in all directions.
After registering the scans using geometry alone ($\bar w_i=w_i^g$), we average the per-scan matrices $\mathbf M$ from~\eqref{eq:current_profile} to obtain the positive-definite baseline matrix $\mathbf M_{\mathrm{ref}}$.

During online registration, we compute $\mathbf M$ at each iteration using the same matched points ($\mathcal C\subseteq\mathcal P$) and weights as in pose estimation.
When $\widehat{\mathbf v}$ is valid, the match weight $\bar w_i=w_i^g\,p_i$ combines the geometric weight $w_i^g$ with the stationarity weight $p_i$ from~\eqref{eq:static_confidence}.
Otherwise, $\bar w_i=w_i^g$.

\subsubsection{Comparison with the Calibrated Baseline}
Even in the calibration data, geometric constraints can be stronger in some directions than in others.
Thus, the direction with the weakest constraints in the current scan need not show the largest reduction relative to the baseline.
To quantify the relative change in each direction, we whiten $\mathbf M$ with respect to $\mathbf M_{\mathrm{ref}}$.
Geometric constraints may weaken along directions that do not coincide with the body axes.
We therefore use the eigendecomposition of the whitened matrix $\mathbf Q$~\cite{zhang2016degeneracy,tuna2024xicp} to form $\mathbf D$, which records the relative decrease in constraint strength along each principal direction.
\begin{equation}
\begin{aligned}
\mathbf Q &= \mathbf M_{\mathrm{ref}}^{-1/2}\mathbf M\mathbf M_{\mathrm{ref}}^{-1/2}
= \mathbf V\operatorname{diag}(\boldsymbol\mu)\mathbf V^{\mathsf T},\\
\mathbf D &= \mathbf V\operatorname{diag}\!\left([1-\boldsymbol\mu]_0^1\right)\mathbf V^{\mathsf T},
\end{aligned}
\label{eq:whitened_profile}
\end{equation}
where $[x]_0^1=\min(1,\max(0,x))$ is applied elementwise.
The orthonormal eigenvectors of $\mathbf Q$ form the columns of $\mathbf V$ and define the principal directions in whitened coordinates.
Each eigenvalue $\mu$ gives the ratio of the current trace-normalized constraint strength to its calibrated value along the corresponding body-frame direction.
To prevent increases in some directions from offsetting reductions in others, $\mathbf D$ retains \mbox{$1-\mu$} for $\mu<1$ and assigns zero otherwise.

\subsubsection{Per-Axis Doppler Weights}
To assign a Doppler weight to each body axis $j\in\{x,y,z\}$, we express its unit vector $\mathbf e_j$ in the whitened coordinates of~\eqref{eq:whitened_profile} as $\mathbf M_{\mathrm{ref}}^{1/2}\mathbf e_j$.
The constraint deficiency score $s_j\in[0,1]$ measures how much the geometric constraints on axis $j$ have weakened relative to the baseline.
We compute $s_j$ as a weighted average of the relative reductions in geometric constraint strength recorded in $\mathbf D$.
For each principal direction of $\mathbf Q$, the weight is proportional to the squared projection of $\mathbf M_{\mathrm{ref}}^{1/2}\mathbf e_j$ onto that direction.
Using a threshold $\tau\in[0,1)$, we map the score $s_j$ to the Doppler weight $a_j\in[0,1]$ for body axis $j$.
\begin{equation}
s_j=\frac{\mathbf e_j^{\mathsf T}\mathbf M_{\mathrm{ref}}^{1/2}
\mathbf D\mathbf M_{\mathrm{ref}}^{1/2}\mathbf e_j}
{\mathbf e_j^{\mathsf T}\mathbf M_{\mathrm{ref}}\mathbf e_j},
\qquad a_j=\left[\frac{s_j-\tau}{1-\tau}\right]_0^1.
\label{eq:activation}
\end{equation}
To limit the influence of Doppler measurement noise when geometric constraints fluctuate slightly, we set $a_j=0$ for $s_j\le\tau$ and increase $a_j$ linearly with $s_j$ for $s_j>\tau$.
If the ego-velocity estimate is invalid or too few valid point-to-plane matches remain, we set all three weights to zero.

\subsection{Joint Geometric--Doppler Pose Optimization}
\label{subsec:joint_estimation}
At each Gauss--Newton iteration, we update the per-axis Doppler weights $a_j$ according to~\eqref{eq:activation} and compute the pose increment from the weighted geometric residuals and the weighted Doppler velocity residual.

Over the short interframe interval $\Delta t_k$, the average translational velocity inferred from consecutive poses should be close to the scan-end ego-velocity estimate from~\eqref{eq:velocity_covariance}.
Since the interframe displacement is expressed in the world frame, we use $\mathbf R_k$ to rotate the body-frame estimate $\widehat{\mathbf v}_k$ into the same frame.
With the previous pose $\mathbf T_{k-1}$ fixed, we define the 3D Doppler velocity residual as
\begin{equation}
\mathbf r^v(\mathbf T_k)=
\frac{\mathbf t_k-\mathbf t_{k-1}}{\Delta t_k}
-\mathbf R_k\widehat{\mathbf v}_k.
\label{eq:doppler_residual}
\end{equation}

In the body frame, the inverse covariance $\boldsymbol\Sigma_v^{-1}$ accounts for uncertainty in the ego-velocity estimate, while the weights $a_j$ limit the influence of Doppler measurements along well-constrained axes.
To scale the residual component along each body axis $j$ by $\sqrt{a_j}$, we define the diagonal matrix $\mathbf A=\operatorname{diag}(\sqrt{a_x},\sqrt{a_y},\sqrt{a_z})$ and express the weighted Doppler information matrix in the world frame as
\begin{equation}
\boldsymbol\Omega_v
=\mathbf R\mathbf A\boldsymbol\Sigma_v^{-1}\mathbf A\mathbf R^{\mathsf T}.
\label{eq:doppler_information}
\end{equation}

Linearizing the residuals in~\eqref{eq:geometric_residual} and~\eqref{eq:doppler_residual} at the current pose estimate $\mathbf T$ yields the Jacobians $\mathbf J_{g,i}$ and $\mathbf J_v$, respectively.
In both Jacobians, the first three columns correspond to translation and the last three to rotation.
With the match weights $\bar w_i$ and the Doppler information matrix $\boldsymbol\Omega_v$ held fixed for this update, the pose increment $\Delta\boldsymbol\xi\in\mathbb R^6$ satisfies the joint Gauss--Newton system
\begin{equation}
\begin{aligned}
\mathbf H_v&=\mathbf J_v^{\mathsf T}\boldsymbol\Omega_v\mathbf J_v,\\
(\mathbf H_g+\mathbf H_v)\Delta\boldsymbol\xi
&=-(\mathbf b_g+\mathbf J_v^{\mathsf T}\boldsymbol\Omega_v\mathbf r^v),
\end{aligned}
\label{eq:joint_gn}
\end{equation}
where $\mathbf H_g=\sum_{i\in\mathcal C}\bar w_i\mathbf J_{g,i}^{\mathsf T}\mathbf J_{g,i}$ and $\mathbf b_g=\sum_{i\in\mathcal C}\bar w_i\mathbf J_{g,i}^{\mathsf T}r_i^g$ are the contributions of the geometric residuals to the Hessian and gradient, respectively.
We apply the increment $\Delta\boldsymbol\xi$ from~\eqref{eq:joint_gn} by left multiplication, \mbox{$\mathbf T\leftarrow\exp((\Delta\boldsymbol\xi)^\wedge)\mathbf T$}, where $(\cdot)^\wedge$ maps $\mathbb R^6$ to $\mathfrak{se}(3)$.
We recompute the point-to-plane matches, geometric weights $w_i^g$, and per-axis Doppler weights $a_j$ after each pose update until convergence.

\begin{figure}[!t]
    \centering
    \includegraphics[width=0.92\columnwidth]{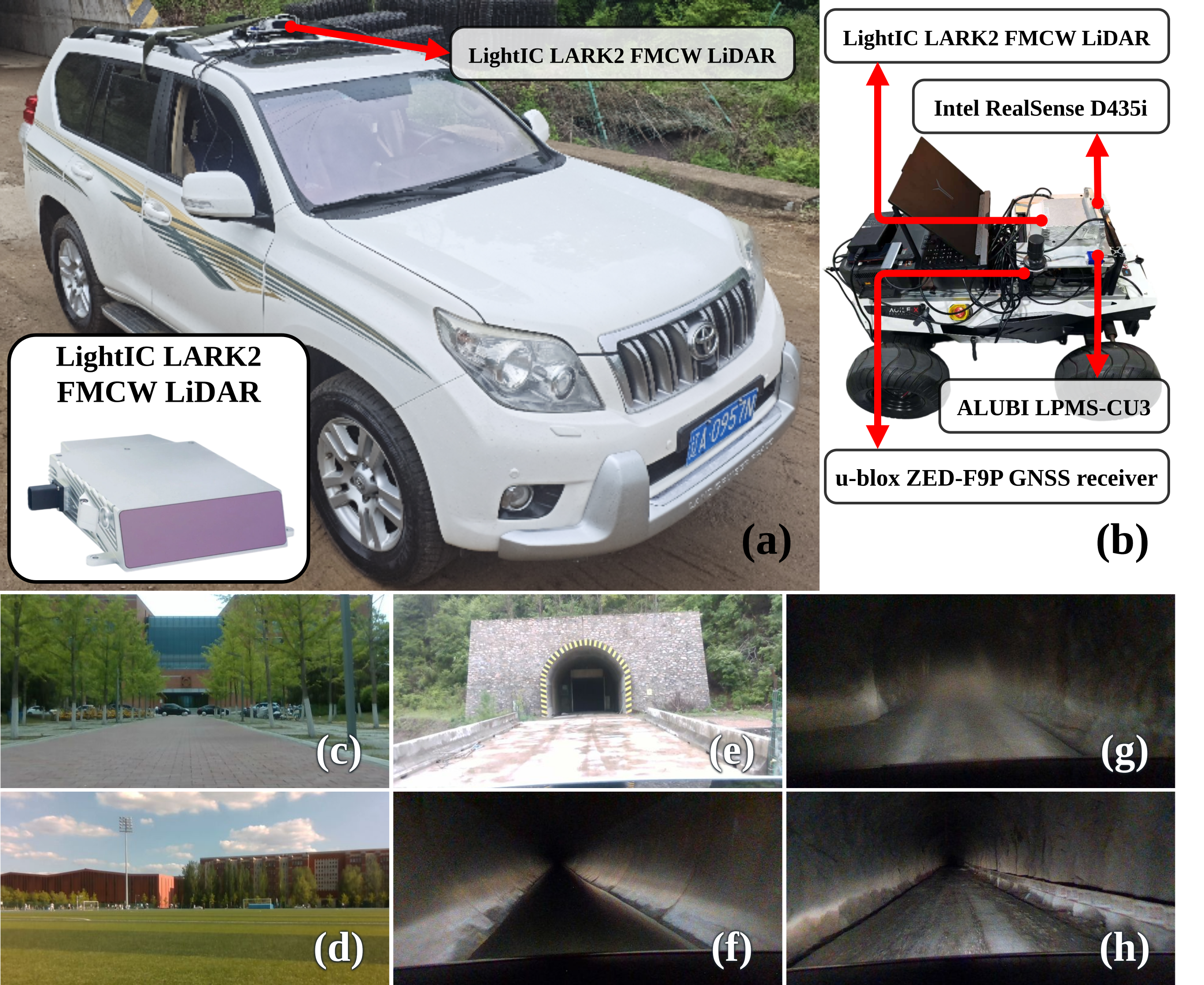}
    \caption{Data collection platforms and test environments.
    (a) Test vehicle and (b) AgileX wheeled platform, both equipped with a LightIC LARK2 FMCW LiDAR.
    (c) Campus road and (d) playground.
    (e)--(h) The 20\,km water-conveyance tunnel route, including the smooth-walled section in~(f).}
    \label{fig:platform}
\end{figure}

\section{EXPERIMENTS}
\label{sec:experiments}
We evaluate GOOD-LO on public and self-collected datasets \mbox{(Sec.~\ref{subsec:setup})}.
First, we compare GOOD-LO with existing odometry methods in terms of robustness and accuracy across diverse environments (Sec.~\ref{subsec:performance}).
We then assess ego-velocity estimation under dynamic interference and the effect of pointwise stationarity weights on odometry accuracy (Sec.~\ref{subsec:bev_evaluation}).
Finally, we evaluate whether on-demand Doppler fusion reduces drift in geometrically degenerate environments and preserves pose accuracy in well-constrained scenes (Sec.~\ref{subsec:fusion_evaluation}).

\subsection{Experimental Setup}
\label{subsec:setup}

\textbf{Datasets and platforms.}
The 29 sequences in Table~\ref{tab:public} come from two public datasets, Boreas-RT~\cite{lisus2026boreasrt} and Picking Up Speed~\cite{wu2023picking}.
On urban roads with rich geometric structure (\emph{Normal}), we examine whether Doppler fusion preserves pose estimation accuracy.
In contrast, open highways (\emph{Highway}) offer few nearby features, and tunnels (\emph{Tunnel}) have smooth walls and repetitive geometry.
Both settings test odometry robustness when geometric constraints along the direction of travel are weak.

\setcounter{topnumber}{1}
\begin{table*}[!t]
\centering
\caption{Odometry performance and ablations on public datasets}
\label{tab:public}
\scriptsize
\setlength{\tabcolsep}{0pt}
\renewcommand{\arraystretch}{0.92}
\setlength{\aboverulesep}{0.30ex}
\setlength{\belowrulesep}{0.30ex}
\begin{tabular*}{\linewidth}{@{\extracolsep{\fill}}cclccccccccc@{}}
\toprule
 & & & \multicolumn{4}{c}{Baselines} & & \multicolumn{4}{c}{Ablations} \\
\cmidrule(lr){4-7}\cmidrule(lr){9-12}
Dataset & Scene & Sequence
& KISS-ICP & STEAM-ICP\rlap{\ct} & STEAM-DICP\rlap{\ct} & Traj-LO\rlap{\ct}
& Full & $-$Weight & $-$Static & $-$BEV & Geom. \\
\midrule
\multirow{21}{*}{\rotatebox[origin=c]{90}{{\scriptsize\bfseries Boreas-RT}}} & \multirow{9}{*}{Normal} & 12-03 13:13 & \tblpublic{0.281}{0.104} & \tblpublic{\underline{0.230}}{\underline{0.079}} & \tblpublic{0.408}{0.113} & \tblpublic{0.256}{\textbf{0.073}} & \tblpublic{\textbf{0.226}}{\underline{0.079}} & \tblpublic{0.253}{0.085} & \tblpublic{0.247}{0.078} & \tblpublic{0.245}{0.077} & \tblpublic{0.235}{0.075} \\
 &  & 12-03 13:34 & \tblpublic{0.254}{0.082} & \tblpublic{\underline{0.244}}{0.081} & \tblpublic{0.391}{0.107} & \tblpublic{0.271}{\textbf{0.066}} & \tblpublic{\textbf{0.226}}{\underline{0.072}} & \tblpublic{0.264}{0.084} & \tblpublic{0.262}{0.085} & \tblpublic{0.263}{0.081} & \tblpublic{0.237}{0.075} \\
 &  & 12-05 14:12 & \tblpublic{0.332}{0.115} & \tblpublic{\textbf{0.184}}{\underline{0.066}} & \tblpublic{0.337}{0.102} & \tblpublic{\underline{0.222}}{\textbf{0.054}} & \tblpublic{0.259}{0.105} & \tblpublic{0.302}{0.116} & \tblpublic{0.294}{0.112} & \tblpublic{0.519}{0.107} & \tblpublic{0.262}{0.100} \\
 &  & 12-05 14:25 & \tblpublic{0.269}{0.074} & \tblpublic{\textbf{0.198}}{\textbf{0.051}} & \tblpublic{0.356}{0.072} & \tblpublic{\underline{0.246}}{\underline{0.058}} & \tblpublic{0.263}{0.071} & \tblpublic{0.278}{0.093} & \tblpublic{0.271}{0.089} & \tblpublic{0.260}{0.086} & \tblpublic{0.257}{0.077} \\
 &  & 12-10 12:07 & \tblpublic{0.283}{0.088} & \tblpublic{\textbf{0.215}}{\textbf{0.066}} & \tblpublic{0.392}{0.096} & \tblpublic{0.258}{\underline{0.067}} & \tblpublic{\underline{0.220}}{0.070} & \tblpublic{0.242}{0.076} & \tblpublic{0.246}{0.075} & \tblpublic{0.240}{0.071} & \tblpublic{0.229}{0.070} \\
 &  & 12-10 12:24 & \tblpublic{0.259}{0.083} & \tblpublic{\underline{0.216}}{\underline{0.067}} & \tblpublic{0.355}{0.090} & \tblpublic{0.275}{0.069} & \tblpublic{\textbf{0.211}}{\textbf{0.066}} & \tblpublic{0.275}{0.087} & \tblpublic{0.270}{0.085} & \tblpublic{0.262}{0.081} & \tblpublic{0.224}{0.071} \\
 &  & 12-10 12:56 & \tblpublic{0.304}{0.092} & \tblpublic{\underline{0.227}}{0.072} & \tblpublic{0.386}{0.098} & \tblpublic{0.276}{\textbf{0.067}} & \tblpublic{\textbf{0.212}}{\underline{0.070}} & \tblpublic{0.245}{0.079} & \tblpublic{0.250}{0.076} & \tblpublic{0.246}{0.074} & \tblpublic{0.232}{0.072} \\
 &  & 12-23 16:44 & \tblpublic{0.274}{0.117} & \tblpublic{\textbf{0.188}}{\underline{0.080}} & \tblpublic{0.410}{0.129} & \tblpublic{\underline{0.217}}{\textbf{0.054}} & \tblpublic{0.244}{0.120} & \tblpublic{0.314}{0.143} & \tblpublic{0.297}{0.134} & \tblpublic{0.283}{0.127} & \tblpublic{0.240}{0.141} \\
 &  & 01-08 11:22 & \tblpublic{0.262}{0.077} & \tblpublic{\textbf{0.179}}{\underline{0.057}} & \tblpublic{0.315}{0.079} & \tblpublic{\underline{0.229}}{\textbf{0.054}} & \tblpublic{0.233}{0.076} & \tblpublic{0.290}{0.110} & \tblpublic{0.274}{0.102} & \tblpublic{0.264}{0.093} & \tblpublic{0.219}{0.073} \\
\cmidrule(lr){2-12}
 & \multirow{4}{*}{\shortstack{Highway}} & 12-04 11:45 & \tblpublicfail & \tblpublicfail & \tblpublic{\underline{1.76}}{\underline{0.653}} & \tblpublicfail & \tblpublic{\textbf{0.352}}{\textbf{0.173}} & \tblpublic{0.387}{0.184} & \tblpublicfail & \tblpublicfail & \tblpublicfail \\
 &  & 12-04 11:56 & \tblpublicfail & \tblpublicfail & \tblpublicfail & \tblpublicfail & \tblpublic{\textbf{0.434}}{\textbf{0.231}} & \tblpublic{0.479}{0.249} & \tblpublic{0.578}{0.277} & \tblpublicfail & \tblpublicfail \\
 &  & 12-04 12:08 & \tblpublic{1.24}{\underline{0.286}} & \tblpublicfail & \tblpublic{\underline{1.05}}{0.347} & \tblpublicfail & \tblpublic{\textbf{0.412}}{\textbf{0.184}} & \tblpublic{0.417}{0.184} & \tblpublic{0.685}{0.236} & \tblpublic{0.661}{0.249} & \tblpublic{0.656}{0.226} \\
 &  & 12-04 12:19 & \tblpublicfail & \tblpublicfail & \tblpublic{\underline{0.910}}{\underline{0.310}} & \tblpublicfail & \tblpublic{\textbf{0.364}}{\textbf{0.191}} & \tblpublic{0.389}{0.189} & \tblpublic{0.564}{0.250} & \tblpublicfail & \tblpublic{0.600}{0.326} \\
\cmidrule(lr){2-12}
 & \multirow{8}{*}{\shortstack{Tunnel}} & 12-04 14:28 & \tblpublicfail & \tblpublicfail & \tblpublic{\underline{0.416}}{\underline{0.147}} & \tblpublicfail & \tblpublic{\textbf{0.307}}{\textbf{0.121}} & \tblpublic{0.315}{0.121} & \tblpublic{0.299}{0.124} & \tblpublic{0.310}{0.112} & \tblpublicfail \\
 &  & 12-04 14:34 & \tblpublicfail & \tblpublicfail & \tblpublic{\textbf{0.405}}{\textbf{0.164}} & \tblpublic{0.591}{0.181} & \tblpublic{\underline{0.446}}{\underline{0.170}} & \tblpublic{0.412}{0.175} & \tblpublic{0.386}{0.126} & \tblpublic{0.407}{0.135} & \tblpublicfail \\
 &  & 12-04 14:38 & \tblpublicfail & \tblpublicfail & \tblpublic{\underline{0.426}}{\underline{0.152}} & \tblpublicfail & \tblpublic{\textbf{0.296}}{\textbf{0.118}} & \tblpublic{0.318}{0.135} & \tblpublic{0.299}{0.159} & \tblpublic{0.293}{0.158} & \tblpublicfail \\
 &  & 12-04 14:44 & \tblpublicfail & \tblpublicfail & \tblpublic{\underline{0.311}}{0.156} & \tblpublic{\textbf{0.300}}{\textbf{0.097}} & \tblpublic{0.320}{\underline{0.132}} & \tblpublic{0.349}{0.138} & \tblpublic{0.315}{0.133} & \tblpublic{0.328}{0.112} & \tblpublicfail \\
 &  & 12-04 14:50 & \tblpublicfail & \tblpublicfail & \tblpublic{\underline{0.449}}{\underline{0.151}} & \tblpublicfail & \tblpublic{\textbf{0.343}}{\textbf{0.122}} & \tblpublic{0.356}{0.117} & \tblpublic{0.344}{0.141} & \tblpublic{0.354}{0.129} & \tblpublicfail \\
 &  & 12-04 14:59 & \tblpublicfail & \tblpublicfail & \tblpublic{\underline{0.397}}{\underline{0.177}} & \tblpublicfail & \tblpublic{\textbf{0.348}}{\textbf{0.137}} & \tblpublic{0.348}{0.121} & \tblpublic{0.320}{0.120} & \tblpublic{0.339}{0.114} & \tblpublicfail \\
 &  & 12-04 15:10 & \tblpublicfail & \tblpublicfail & \tblpublic{0.396}{0.180} & \tblpublic{\textbf{0.321}}{\textbf{0.131}} & \tblpublic{\underline{0.368}}{\underline{0.153}} & \tblpublic{0.375}{0.144} & \tblpublic{0.367}{0.193} & \tblpublic{0.368}{0.170} & \tblpublicfail \\
 &  & 12-04 15:24 & \tblpublicfail & \tblpublicfail & \tblpublic{0.380}{0.188} & \tblpublic{\textbf{0.313}}{\textbf{0.095}} & \tblpublic{\underline{0.353}}{\underline{0.152}} & \tblpublic{0.372}{0.156} & \tblpublic{0.343}{0.121} & \tblpublic{0.347}{0.118} & \tblpublic{0.639}{0.118} \\
\midrule
\multirow{8}{*}{\rotatebox[origin=c]{90}{{\scriptsize\bfseries\shortstack{Picking Up\\Speed}}}} & \multirow{4}{*}{\shortstack{Tunnel}} & 00 & \tblpublicfail & \tblpublic{\underline{2.41}}{0.808} & \tblpublic{2.54}{\textbf{0.798}} & \tblpublic{2.42}{\underline{0.806}} & \tblpublic{\textbf{2.36}}{0.851} & \tblpublic{2.36}{0.817} & \tblpublic{2.36}{0.847} & \tblpublic{2.36}{0.857} & \tblpublicfail \\
 &  & 01 & \tblpublicfail & \tblpublicfail & \tblpublic{\underline{2.90}}{\underline{1.56}} & \tblpublicfail & \tblpublic{\textbf{2.77}}{\textbf{1.22}} & \tblpublic{2.80}{1.21} & \tblpublic{2.84}{1.26} & \tblpublic{2.85}{1.29} & \tblpublicfail \\
 &  & 02 & \tblpublicfail & \tblpublicfail & \tblpublic{\underline{0.969}}{\textbf{1.27}} & \tblpublicfail & \tblpublic{\textbf{0.966}}{\underline{1.32}} & \tblpublic{0.982}{1.31} & \tblpublic{0.995}{1.31} & \tblpublic{0.992}{1.33} & \tblpublicfail \\
 &  & 03 & \tblpublic{\underline{1.55}}{0.410} & \tblpublicfail & \tblpublic{8.81}{2.14} & \tblpublic{1.71}{\underline{0.388}} & \tblpublic{\textbf{1.46}}{\textbf{0.374}} & \tblpublic{1.51}{0.380} & \tblpublic{1.54}{0.387} & \tblpublic{1.54}{0.388} & \tblpublic{1.52}{0.385} \\
\cmidrule(lr){2-12}
 & \multirow{4}{*}{Normal} & 04 & \tblpublic{0.434}{0.142} & \tblpublic{\textbf{0.275}}{0.079} & \tblpublic{\underline{0.292}}{\underline{0.075}} & \tblpublic{\textbf{0.275}}{\textbf{0.072}} & \tblpublic{0.327}{0.097} & \tblpublic{0.312}{0.090} & \tblpublic{0.329}{0.098} & \tblpublic{0.333}{0.100} & \tblpublic{0.345}{0.104} \\
 &  & 05 & \tblpublic{\underline{0.251}}{0.106} & \tblpublic{\underline{0.251}}{\underline{0.074}} & \tblpublic{0.277}{\textbf{0.072}} & \tblpublic{2.24}{0.172} & \tblpublic{\textbf{0.240}}{0.086} & \tblpublic{0.229}{0.080} & \tblpublic{0.224}{0.084} & \tblpublic{0.225}{0.085} & \tblpublic{0.238}{0.092} \\
 &  & 06 & \tblpublic{0.460}{0.185} & \tblpublic{\underline{0.319}}{\underline{0.097}} & \tblpublic{\textbf{0.285}}{\textbf{0.081}} & \tblpublic{0.376}{0.134} & \tblpublic{0.354}{0.126} & \tblpublic{0.333}{0.117} & \tblpublic{0.350}{0.125} & \tblpublic{0.352}{0.126} & \tblpublic{0.374}{0.133} \\
 &  & 07 & \tblpublic{0.383}{0.110} & \tblpublic{\textbf{0.245}}{\textbf{0.071}} & \tblpublic{0.271}{\underline{0.081}} & \tblpublic{\underline{0.260}}{0.084} & \tblpublic{0.272}{0.088} & \tblpublic{0.282}{0.085} & \tblpublic{0.275}{0.086} & \tblpublic{0.271}{0.085} & \tblpublic{0.275}{0.085} \\
\bottomrule
\end{tabular*}
\tabnote{We report KITTI $t_{\rm rel}$ (\%) / $r_{\rm rel}$ (deg/100\,m) averaged over five runs per sequence (Sec.~\ref{subsec:setup}).
We mark the \textbf{lowest} and \underline{second-lowest} errors among the baselines and GOOD-LO (Full).
$-$Weight omits directional Doppler weighting, and $-$Static omits pointwise stationarity weights.
$-$BEV skips candidate selection by BEV spatial coverage and estimates ego-velocity directly with IRLS.
Geom.\ uses geometry-only registration.
$\times$ denotes tracking failure or severe drift, and \ct\ marks continuous-time methods.}
\end{table*}

\begin{table}[!t]
\centering
\caption{Odometry performance on self-collected data}
\label{tab:self}
\scriptsize
\setlength{\tabcolsep}{0pt}
\renewcommand{\arraystretch}{0.94}
\setlength{\aboverulesep}{0.30ex}
\setlength{\belowrulesep}{0.30ex}
\newcommand{\tblselfrot}[2]{\makebox[2.4em][r]{#1}\makebox[0.6em][c]{/}\makebox[2.4em][l]{#2}}
\begin{tabular*}{\linewidth}{@{\extracolsep{\fill}}lccccc@{}}
\toprule
 & \multicolumn{4}{c}{KITTI $t_{\rm rel}/r_{\rm rel}$} & E2E \\
\cmidrule(lr){2-5}\cmidrule(lr){6-6}
Method
& \shortstack{Campus\\(4.0\,km)}
& \shortstack{Library\\(0.8\,km)}
& \shortstack{PG01\\(1.6\,km)}
& \shortstack{PG02\\(1.4\,km)}
& \shortstack{Tunnel\\(20\,km)} \\
\midrule
KISS-ICP
& \tblselfrot{0.894}{0.497}
& \tblselfrot{1.298}{0.915}
& \tblselffail
& \tblselfrot{1.984}{\underline{0.505}}
& $\times$ \\
STEAM-ICP\ct
& \tblselffail
& \tblselfrot{\textbf{0.848}}{\textbf{0.713}}
& \tblselffail
& \tblselffail
& $\times$ \\
STEAM-DICP\ct
& \tblselffail
& \tblselfrot{7.674}{4.647}
& \tblselffail
& \tblselffail
& $\times$ \\
Traj-LO\ct
& \tblselfrot{\textbf{0.734}}{\textbf{0.415}}
& \tblselfrot{\underline{0.895}}{\underline{0.728}}
& \tblselffail
& \tblselfrot{\textbf{0.467}}{\textbf{0.390}}
& $\times$ \\
\textbf{GOOD-LO}
& \tblselfrot{\underline{0.885}}{\underline{0.489}}
& \tblselfrot{1.038}{0.732}
& \tblselfrot{\textbf{0.764}}{\textbf{0.540}}
& \tblselfrot{\underline{0.554}}{0.509}
& \textbf{1163} \\
\bottomrule
\end{tabular*}
\tabnote{The \emph{Tunnel} column gives the GNSS-referenced entry-to-exit translation error (E2E,~m).
The other columns give KITTI $t_{\rm rel}$ (\%) / $r_{\rm rel}$ (deg/100\,m).
Errors are averages over five runs (Sec.~\ref{subsec:setup}).
Rankings and symbols ($\times$ and \ct) follow Table~\ref{tab:public}.
PG01 and PG02 are playground routes.}
\end{table}

We also collected data along five routes using a test vehicle and an AgileX wheeled platform (Fig.~\ref{fig:platform}).
Both carried a LightIC LARK2 FMCW LiDAR~\cite{lightic_lark} ($120^{\circ}\!\times\!18.5^{\circ}$, 10\,Hz).
\emph{Campus} and \emph{Library} are rich in geometric features, whereas the playground routes (\emph{PG01} and \emph{PG02}) provide weak geometric constraints in the direction of travel.
The 20\,km \emph{Tunnel} route includes a 10\,km section with smooth walls.
Real-time kinematic positioning provides reference positions and velocities.
We obtain reference orientations by fusing global navigation satellite system (GNSS) data with measurements from an inertial measurement unit.

\begin{figure}[t]
\centering
    \includegraphics[width=0.9\linewidth]{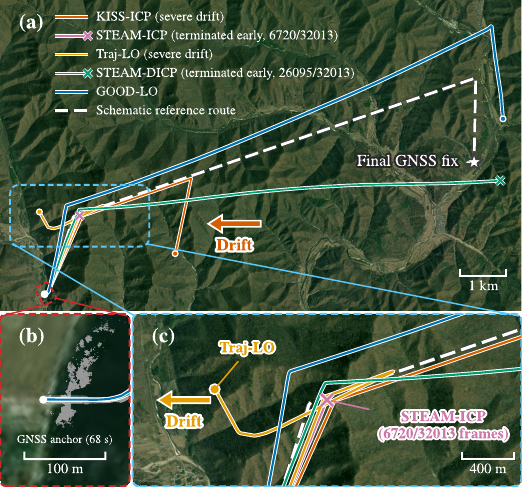}
    \caption{Trajectories on the 20\,km water-conveyance tunnel route.
    (a) Satellite view with estimated trajectories, the schematic reference route (dashed), and the final GNSS fix (star).
    (b) Enlarged view of the starting area (red box) with the GNSS anchor and the GOOD-LO map (gray).
    (c) Detail of the tunnel segment in the blue box.}
    \label{fig:tunnel_route}
\end{figure}

\textbf{Baselines and evaluation metrics.}
We compare our method with KISS-ICP~\cite{vizzo2023kissicp} and three continuous-time methods (STEAM-ICP, Doppler-aided STEAM-DICP~\cite{wu2023picking}, and \mbox{Traj-LO}~\cite{zheng2024trajlo}).
Following the KITTI protocol~\cite{geiger2012kitti}, we report relative translation error $t_{\rm rel}$ (\%) and relative rotation error $r_{\rm rel}$ (deg/100\,m).
Both errors are computed without scale correction over all available trajectory segments of lengths $100,200,\ldots,800$\,m.
For the 20\,km \emph{Tunnel} route, we report the GNSS-referenced entry-to-exit translation error (E2E,~m).

\begin{figure*}[!t]
    \centering
    \scalebox{0.96}[0.96]{\includegraphics[width=\textwidth]{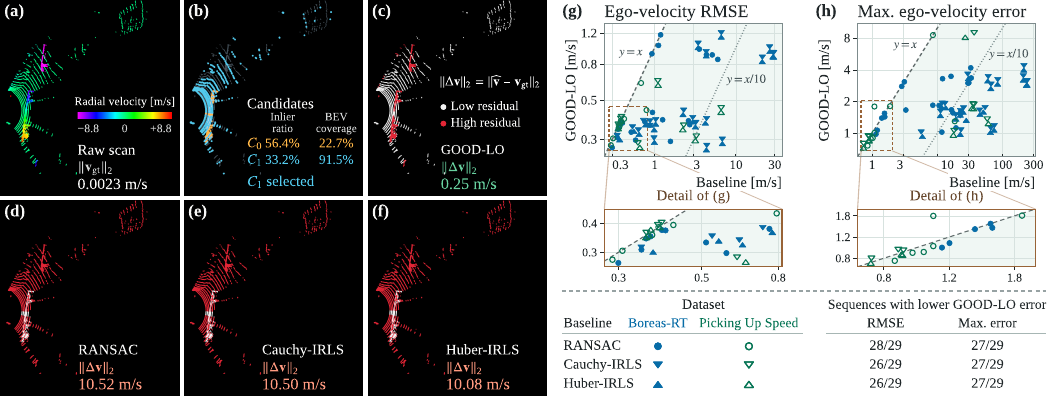}}
    \caption{Ego-velocity estimation under dynamic interference.
    (a) Boreas-RT scan (\emph{2024-12-05-14-12}) colored by measured radial velocity.
    (b) Inlier ratio and BEV coverage for $C_0$ and $C_1$.
    (c)--(f) Pointwise Doppler residuals and 3D ego-velocity errors $\lVert\Delta\mathbf v\rVert_2$ for GOOD-LO, RANSAC, Cauchy-IRLS, and Huber-IRLS, respectively.
    (g) Root mean square error (RMSE) and (h) maximum error for each of 29 public sequences.
    Markers below $y=x$ indicate that GOOD-LO has a lower error than the corresponding baseline.}
    \label{fig:frontend}
\end{figure*}

\textbf{Ablations and implementation.}
Table~\ref{tab:public} also compares Full with four variants that share the same ICP framework.
$-$Weight retains the Doppler velocity residual without per-axis weighting, whereas Geom.\ uses geometry alone.
We report the mean of five runs on each sequence.
We tune the parameters but use the same input range \mbox{(3--150\,m)} and voxel size for all methods.
GOOD-LO uses separate $80\times24$ grids for angular subsampling and candidate selection by BEV spatial coverage.
We calibrate its baseline matrices offline using geometry-only registration on nine held-out Boreas-RT runs and separate LARK2 runs.
On the shared test platform (AMD Ryzen~9 8940HX, 32\,GB RAM), GOOD-LO processes scans in real time at 10\,Hz.

\suppressfloats[t]
\begin{figure}[t]
\centering
    \scalebox{0.96}[0.96]{\includegraphics[width=\linewidth]{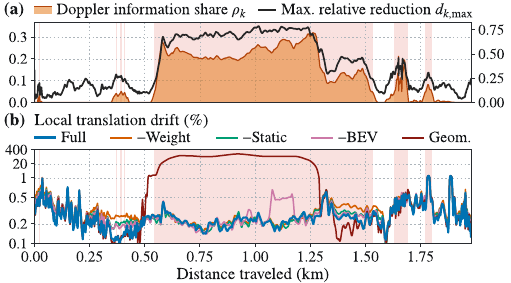}}
    \caption{Doppler fusion in a tunnel (Boreas-RT \emph{2024-12-04-14-28}).
    (a) Doppler information share $\rho_k$ (orange, left axis) and maximum reduction in geometric constraint strength relative to the calibrated baseline ($d_{k,\max}$, black, right axis).
    (b) Smoothed local translation drift over 100\,m segments.
    Pink bands mark $\rho_k>0.04$.}
    \label{fig:shaping}
\end{figure}

\subsection{Overall Odometry Performance}
\label{subsec:performance}

\textbf{Comparison across environments.}
In well-constrained scenes (\emph{Normal}, \emph{Campus}, and \emph{Library}), GOOD-LO achieves pose estimation accuracy broadly comparable to that of the baselines (Tables~\ref{tab:public} and~\ref{tab:self}).
By contrast, the geometry-only baselines often fail or drift severely on the Boreas-RT \emph{Highway} and \emph{Tunnel} sequences, where geometric constraints are weak in the direction of travel (Table~\ref{tab:public}).
GOOD-LO completes all these sequences without severe drift, whereas STEAM-DICP does so on most of them.
On sequences with reported errors for both methods, GOOD-LO generally achieves lower $t_{\rm rel}$.
On every \emph{Tunnel} sequence in Picking Up Speed, GOOD-LO also achieves the lowest $t_{\rm rel}$ among the five methods.
\mbox{GOOD-LO} is the only method to complete our \emph{PG01} playground route without severe drift (Table~\ref{tab:self}).

\textbf{Long tunnel traversal.}
The smooth-walled tunnel segment has a nearly constant cross section, so its geometry provides little information about displacement along the tunnel axis (Fig.~\ref{fig:platform}(f)).
As shown in Fig.~\ref{fig:tunnel_route}, STEAM-ICP and STEAM-DICP terminate early, while KISS-ICP and Traj-LO exhibit severe drift.
GOOD-LO completes the route with an E2E of 1163\,m, or 5.8\% of the total route length (Table~\ref{tab:self}).

\subsection{Ego-Velocity Estimation and Stationarity Weighting}
\label{subsec:bev_evaluation}
We next compare ego-velocity estimates from \mbox{GOOD-LO} and three baselines using the same range-filtered points indexed by $\mathcal P$.
Standard RANSAC selects the candidate with the most inliers, whereas Cauchy-IRLS and Huber-IRLS fit the Doppler model directly to all these points.

\textbf{Candidate selection under dynamic interference.}
In Fig.~\ref{fig:frontend}(a), the LiDAR is stationary while a nearby vehicle is moving.
Candidate $C_0$ has a higher inlier ratio than $C_1$, but its inliers cluster on the vehicle (Fig.~\ref{fig:frontend}(b)).
\mbox{GOOD-LO} selects $C_1$ because its inliers span the static background and occupy more BEV grid cells.
After refitting, \mbox{GOOD-LO} achieves a 3D ego-velocity error of 0.25\,m/s, compared with 10.08--10.52\,m/s for the three baselines \mbox{(Fig.~\ref{fig:frontend}(c)--(f))}.

\textbf{Ego-velocity accuracy across sequences.}
GOOD-LO achieves lower 3D ego-velocity RMSE and maximum error than all three baselines on most public sequences \mbox{(Fig.~\ref{fig:frontend}(g)--(h))}.
On some sequences, the maximum error drops by more than an order of magnitude.

\textbf{Effect on odometry.}
On the Boreas-RT \emph{Highway} sequences, estimating ego-velocity directly with IRLS ($-$BEV) or omitting pointwise stationarity weights ($-$Static) can lead to severe drift or tracking failure (Table~\ref{tab:public}).
Where errors are reported, both variants yield larger translation and rotation errors than GOOD-LO (Full).

\subsection{On-Demand Doppler Fusion}
\label{subsec:fusion_evaluation}
We examine when Doppler fusion improves registration and how per-axis weights affect pose accuracy.

\textbf{Doppler fusion in a tunnel.}
At the final Gauss--Newton linearization of scan $k$, we compute $\mathbf D_k$ from~\eqref{eq:whitened_profile}.
Its largest eigenvalue, $d_{k,\max}$, measures the greatest relative decrease in geometric constraint strength from the calibrated baseline.
For each axis in~\eqref{eq:joint_gn}, we divide the translational information contributed by the Doppler term by the total translational information along that axis.
We average the three ratios to obtain the Doppler information share $\rho_k$.
On the \mbox{Boreas-RT} \emph{Tunnel} sequence in Fig.~\ref{fig:shaping}(a), $\rho_k$ generally rises with $d_{k,\max}$ and falls as geometric constraints recover.
Over the segment where constraints remain weak, Fig.~\ref{fig:shaping}(b) shows much less local translation drift for GOOD-LO (Full) than for geometry-only \mbox{registration (Geom.)}.

\textbf{Accuracy in well-constrained scenes.}
On every \mbox{\emph{Normal}} sequence in \mbox{Boreas-RT}, Full achieves lower $t_{\rm rel}$ and $r_{\rm rel}$ than $-$Weight, which omits directional Doppler weighting \mbox{(Table~\ref{tab:public})}.
These results suggest that limiting the influence of the Doppler velocity residual helps preserve pose accuracy in well-constrained scenes.

\textbf{Allocation of Doppler information across axes.}
To isolate the effect of weight allocation, we compare Full with the two variants marked \emph{Trace match} = Yes in \mbox{Table~\ref{tab:shaping}}.
One uses the same coefficient on all three axes ($a_x=a_y=a_z$).
The other cyclically permutes the three coefficients.
We rescale $\boldsymbol\Omega_v$ to match the trace that Full would yield at the same linearization point.
With nearly identical sums of $\mathrm{tr}(\boldsymbol\Omega_{v,k})$ across scans, Full achieves lower median translation and rotation errors than both variants.

We define $\pi$ as the ratio of Doppler information along the least constrained translation direction to that along the most constrained one.
At the final linearization, these directions are given by the eigenvectors of $\mathbf H_g^{tt}$ corresponding to its smallest and largest eigenvalues, respectively~\cite{zhang2016degeneracy,tuna2024xicp}.
We average the per-sequence medians of $\pi$ over the eight Boreas-RT \emph{Tunnel} sequences.
Full has a much higher ratio than either variant, indicating a greater concentration of Doppler information along the least constrained direction.

\begin{table}[t]
\centering
\caption{Ablation of directional Doppler weighting on Boreas-RT}
\label{tab:shaping}
\scriptsize
\newcommand{\tblshape}[2]{\makebox[2.4em][r]{#1}\makebox[0.6em][c]{/}\makebox[3.0em][l]{#2}}
\setlength{\tabcolsep}{0pt}
\renewcommand{\arraystretch}{1.00}
\setlength{\aboverulesep}{0.30ex}
\setlength{\belowrulesep}{0.30ex}
\begin{tabular*}{\linewidth}{@{\extracolsep{\fill}}lcrrrrc@{}}
\toprule
Variant & \begin{tabular}[c]{@{}c@{}}Trace\\match\end{tabular} & \multicolumn{1}{c}{\begin{tabular}[c]{@{}c@{}}Active\\(\%)\end{tabular}} & \multicolumn{1}{c}{\begin{tabular}[c]{@{}c@{}}Rel.\\trace sum\end{tabular}} & \multicolumn{1}{c}{$\overline{\mathrm{tr}(\boldsymbol{\Omega}_v)}$} & \multicolumn{1}{c}{$\pi$} & $t_{\rm rel}/r_{\rm rel}$ \\
\midrule
GOOD-LO (Full) & Ref. & 65.46 & 1.000$\times$ & 0.175 & 1587.67 & \tblshape{\textbf{0.307}}{\underline{0.1210}} \\
$-$Weight & No & 99.96 & 21.280$\times$ & 3.728 & 63.75 & \tblshape{0.318}{\textbf{0.1209}} \\
Identity baseline & No & 99.80 & 5.651$\times$ & 0.990 & 869.06 & \tblshape{\underline{0.317}}{0.1228} \\
Shared axis weight & Yes & 65.07 & 0.998$\times$ & 0.175 & 66.33 & \tblshape{0.324}{0.1235} \\
Permuted axis weights & No & 65.32 & 0.559$\times$ & 0.098 & 2.51 & \tblshape{0.346}{0.1282} \\
Permuted axis weights & Yes & 64.86 & 0.995$\times$ & 0.174 & 2.58 & \tblshape{0.337}{0.1321} \\
\bottomrule
\end{tabular*}
\tabnote{\emph{Trace match} uses Full's weighting rule to set the target trace at each linearization.
\emph{Active} is the percentage of scans across all 21 sequences for which $\boldsymbol\Omega_{v,k}\ne\mathbf 0$.
We report the mean of the traces $\mathrm{tr}(\boldsymbol\Omega_{v,k})$ at the final linearization of each scan (overbar) and their sum relative to Full (\emph{Rel.~trace~sum}).
For $\pi$, we average the per-sequence medians over the eight tunnel sequences (Sec.~\ref{subsec:fusion_evaluation}).
We average each error over five runs per sequence and report the median of these averages across all 21 sequences (units as in Table~\ref{tab:public}).
We mark the \textbf{lowest} and \underline{second-lowest} errors.}
\end{table}

\textbf{Role of the calibrated baseline.}
With $\mathbf I_3$ in place of $\mathbf M_{\mathrm{ref}}$ (\emph{Identity baseline}), the Doppler velocity term is active in nearly every scan.
This variant has higher median translation and rotation errors than Full \mbox{(Table~\ref{tab:shaping})}.
The results suggest that calibration helps distinguish sensor-induced anisotropy from geometric degeneracy.
We next test how the calibration data affect Doppler weights.
In a leave-one-run-out analysis on Boreas-RT, we use two baselines per run, one calibrated on that run alone and one on the other eight.
In each test, at least 95\% of the absolute weight differences are 0.066 or less.
In 0--4.3\% of valid scans per run, an axis receives zero weight under one baseline and over 0.05 under the other.
Per-axis weights thus vary little across calibration sets.

\section{CONCLUSIONS}
\label{sec:conclusions}
We proposed GOOD-LO, an FMCW LiDAR odometry system that combines Doppler-based ego-velocity estimation with directional Doppler weighting for on-demand fusion.
Experiments show that GOOD-LO estimates ego-velocity more accurately under dynamic interference and suppresses drift in geometrically degenerate environments while preserving pose estimation accuracy in well-constrained scenes.
Future work will explore additional orientation constraints and analyze degeneracy in coupled translation and rotation.
\bibliographystyle{IEEEtran}
\bibliography{ref}
\end{document}